\documentclass[letterpaper]{article} 
\usepackage[preprint]{aaai2027}
\usepackage[hyphens]{url}  
\usepackage{graphicx} 
\usepackage{natbib}  
\usepackage{caption} 
\usepackage{booktabs}
\usepackage{multirow}
\usepackage{tabularx}
\usepackage{colortbl}
\usepackage{makecell}
\newcommand{\Sfig}{\ensuremath{S_{\mathrm{fig}}}}      
\newcommand{\Slit}{\ensuremath{S_{\mathrm{lit}}}}      
\newcommand{\wice}{\ensuremath{w_{\mathrm{ICE}}}}      
\newcommand{\Dfig}{\ensuremath{D_{\mathrm{fig}}}}      
\newcommand{\Daff}{\ensuremath{D_{\mathrm{affect}}}}   
\newcommand{\Siris}{\ensuremath{S_{\mathrm{IRIS}}}}    

\title{Depiction Is Not Understanding: Diagnostic Evaluation of Idiom Image Generation with the IRIS Framework}

\author{
    Zhuochen Liu\textsuperscript{1}, Sarmistha Das\textsuperscript{2},
    Yao Wang\textsuperscript{1}, Kaipeng Li\textsuperscript{1},\\
    Jiankang Chen\textsuperscript{1}, Sriparna Saha\textsuperscript{2},
    Hai-Tao Yu\textsuperscript{1}
}
\affiliations{
    \textsuperscript{1}University of Tsukuba, Tsukuba, Japan\\
    \textsuperscript{2}Indian Institute of Technology Patna, India
}

\begin{document}

\maketitle

\begin{abstract}
Images generated for unfamiliar idioms may depict their literal content while providing little evidence for recovering the intended figurative meaning. This creates a measurement-target mismatch: generic image--text metrics may reward literal correspondence without evaluating intended-meaning recovery. We introduce \textbf{IRIS} (Idiom Recovery through Interpretable Semantic Evaluation), an interpretable framework that separates figurative evidence from literal depiction, gates literal evidence by text-only decomposability, and incorporates evaluative-polarity compatibility. Its primary scalar, \Dfig{}, summarizes performance when one score is needed. We also construct \textbf{MIRAGE}, a multilingual resource of English, Japanese, and Chinese idioms and images from six text-to-image generators. Using a frozen Qwen3.5-4B evaluator, we assess \textbf{IRIS} in two score-blind English studies. In a definition-provided rating study, \Dfig{} achieves Kendall's $\tau_b=.493$ with human ratings of figurative evidence, versus $.383$ for the best-performing generic metric. In a definition-withheld five-choice study, \textbf{IRIS} attains the highest agreement with signed confidence-weighted meaning recovery among all automatic comparators. Applying the same frozen evaluator to \textbf{MIRAGE} yields diagnostic profiles across generators and prompting conditions. \textbf{IRIS} grounds automatic idiom-image evaluation in explicit human measurement targets, supporting transparent assessment of systems that communicate figurative meaning in applications such as language learning and cross-cultural communication.

\end{abstract}

\section{Introduction}
\label{sec:intro}

\begin{figure}[t]
    \centering
    \includegraphics[width=\columnwidth]{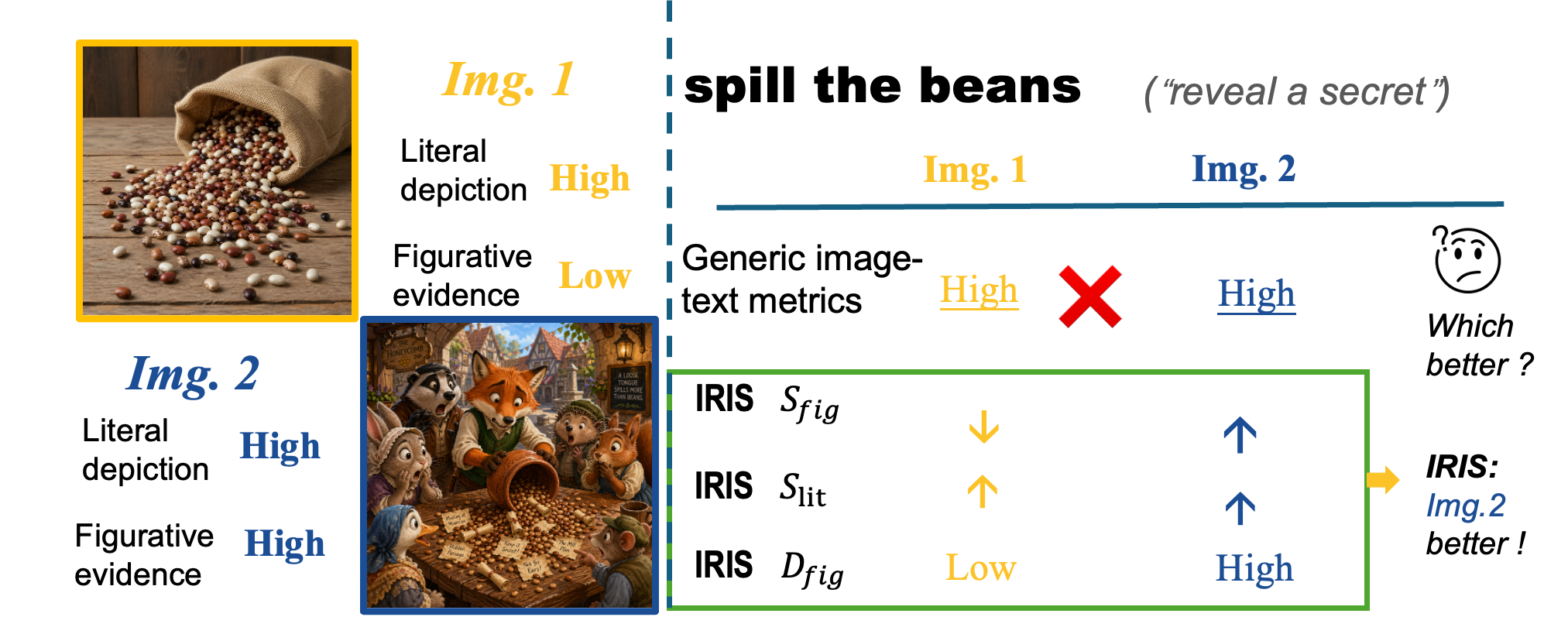}
    \caption{Literal depiction does not imply intended-meaning recovery.
The upper image depicts the literal content of ''spill the beans'' but provides little evidence for its intended meaning, ''reveal a secret'' The lower image adds visual evidence supporting that interpretation. Generic image--text metrics score both images highly, whereas IRIS separates literal depiction from figurative evidence, assigning the literal-only image a lower primary structured score.}
    \label{fig:motivation}
\end{figure}

Text-to-image (T2I) systems are increasingly used where images help convey meaning, including language learning and cross-cultural communication \citep{ali-etal-2024-picture,anschutz-etal-2024-images}. Images can support vocabulary and idiom learning \citep{chun-plass-1996-effects,boers-etal-2009-pictorial}, but an idiom image may faithfully depict the surface words while providing little evidence for recovering the intended figurative meaning. For users interpreting an unfamiliar expression, such literal depiction is insufficient as evidence of intended-meaning recovery and may sometimes encourage a literal interpretation. This creates a measurement challenge: evaluation should distinguish literal depiction from visual evidence supporting intended-meaning recovery (Figure~\ref{fig:motivation}).
Idioms naturally expose this measurement challenge because each expression pairs a specified literal interpretation with an intended figurative meaning. We introduce \textbf{IRIS} (Idiom Recovery through Interpretable Semantic Evaluation), a diagnostic measurement framework organized around four complementary readouts: figurative evidence, literal depiction, text-only decomposability, and evaluative-polarity compatibility. Rather than treating literal depiction as evidence of successful intended-meaning recovery, \textbf{IRIS} conditions its contribution through a theory-constrained text-only decomposability gate while retaining evaluative-polarity compatibility as a complementary diagnostic dimension \citep{nunberg1994idioms,bulkes2017going}. \textbf{IRIS} reports the complete diagnostic profile together with the primary structured scalar \Dfig{} and the optional secondary summary \Siris{}.

\begin{figure*}[t]
\centering
\includegraphics[width=0.9\textwidth]{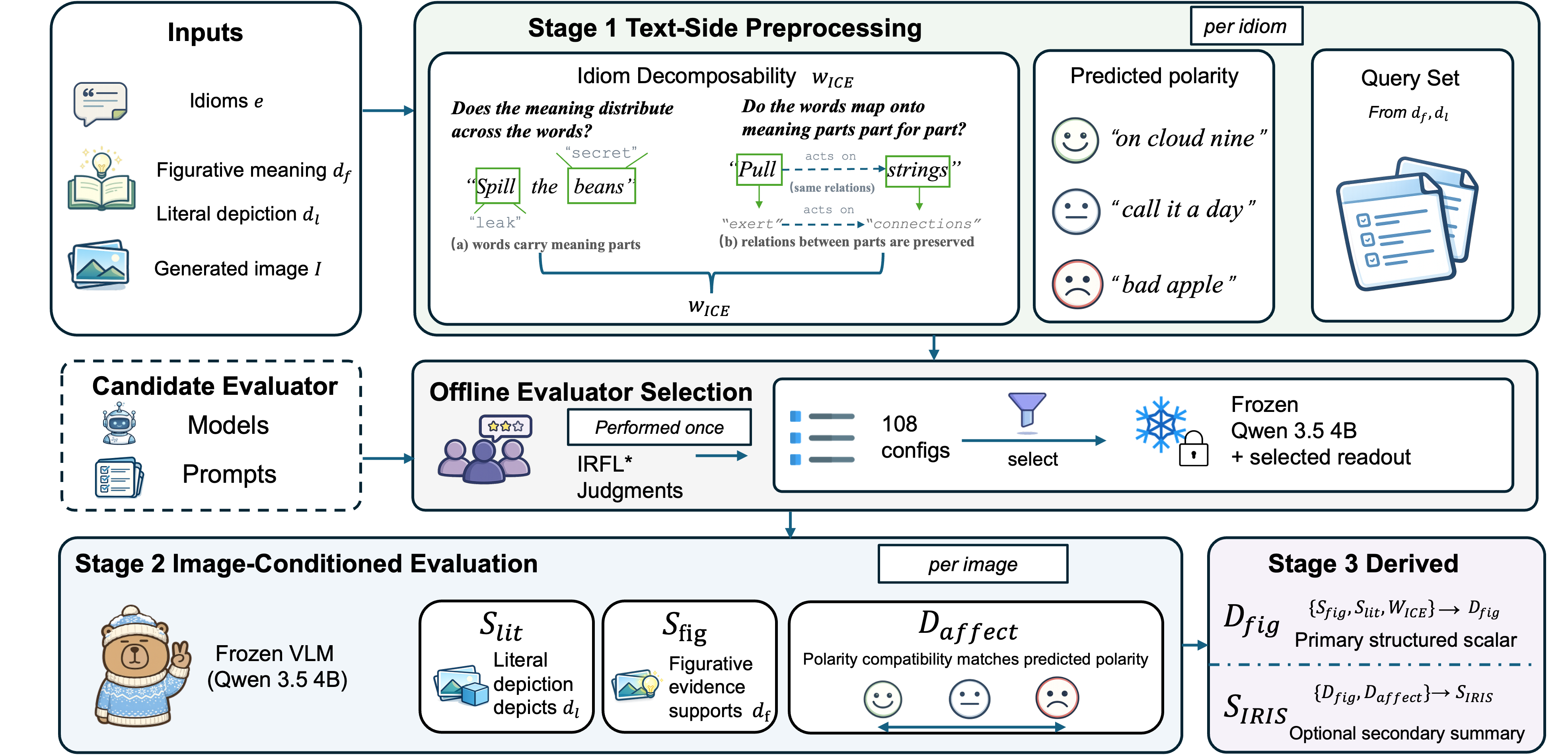}
\caption{Overview of IRIS.
Given an idiom expression \(e\), its specified figurative meaning \(d_f\), literal interpretation \(d_l\), and a generated image \(I\), the evaluator is selected once on IRFL \citep{yosef-etal-2023-irfl} and then frozen. Stage~1 estimates text-only decomposability \(\wice\), predicts evaluative polarity, and prepares the evaluation queries. Stage~2 applies the frozen evaluator to obtain \(\Slit\), \(\Sfig\), and \(\Daff\). Stage~3 deterministically derives the primary structured scalar \(\Dfig\) and the optional secondary summary \(\Siris\).}
\label{fig:overview}
\end{figure*}

We use IRFL, a multimodal figurative language benchmark containing idiom–image associations \citep{yosef-etal-2023-irfl}, only to select and freeze the Qwen3.5-4B implementation; independent evidence of human alignment comes from two score-blind English studies conducted on generated idiom images.
In the definition-provided study, \Dfig{} aligns more strongly with human ratings of figurative evidence than the strongest tested generic metric (Kendall's $\tau_b=.493$ versus $.383$; Holm-adjusted $p=.0367$). In the definition-withheld study, the human target is image-only signed confidence-weighted five-choice meaning recovery. \Dfig{} yields the highest observed agreement among the tested automatic comparators, including $.358$ versus $.262$ against the strongest direct holistic baseline on the common-valid subset. We also construct \textbf{MIRAGE} (Multilingual Idiom Resource for Assessing Generated Expressions), comprising English, Japanese, and Chinese idiom inventories with retained source URLs and images from six text-to-image generators. Applying the same frozen evaluator within each language inventory yields automated diagnostic profiles of generators and prompting conditions under a fixed evaluation protocol. The Japanese and Chinese analyses provide within-inventory automated diagnostics rather than human-validated intended-meaning recovery or a common cross-language measurement scale.

In summary, our main contributions are as follows:
\begin{enumerate}
\item \textbf{A construct based diagnostic measurement framework.}
We introduce \textbf{IRIS}, which organizes evaluation of idiom images around intended-meaning recovery through an interpretable diagnostic profile and derives the primary structured scalar \Dfig{} from that profile.

\item \textbf{Human-alignment evidence under explicitly defined measurement targets.}
Two score-blind English studies evaluate a frozen implementation against definition-provided figurative-evidence ratings and definition-withheld image-only five-choice meaning recovery, providing independent evidence for the reported automated measurements.

\item \textbf{A multilingual resource for within inventory diagnostic evaluation.}
We construct \textbf{MIRAGE} and apply the same frozen evaluator to generate automated diagnostic profiles within the English, Japanese, and Chinese idiom inventories under a fixed evaluation protocol.
\end{enumerate}

\section{Related Work}
\label{sec:related}

Existing T2I metrics emphasize different evaluation targets. CLIPScore measures image--text compatibility, ImageReward is trained from human preferences, and TIFA and VQAScore use visual question answering to assess prompt faithfulness \citep{hessel-etal-2021-clipscore,xu2023imagereward,hu2023tifa,lin2024vqascore}. These metrics are useful, but their interpretation depends on the human evaluation target against which they are validated; recent audits further show that metric behavior varies with that target, prompt design, and annotation protocol \citep{xiao-etal-2023-evaluating-evaluation,pmlr-v267-wallach25a,ross-etal-2024-metric,wiles-etal-2025-gecko}. This distinction is particularly relevant to idiom images, where strong image--text correspondence may reflect successful literal depiction without indicating intended-meaning recovery.

Idiom research provides a theory for separating literal content from figurative meaning. Some idioms distribute their meaning across their component words, while others are less decomposable, and this distinction is gradual rather than categorical \citep{nunberg1994idioms,gibbs1989analyzability}. A large-scale human norming study also measures literal plausibility, predictability, and global decomposability \citep{bulkes2017going}. These findings motivate conditional treatment of literal evidence, whereas its contribution to human intended-meaning recovery remains an empirical question.

Multimodal figurative-language benchmarks study several related tasks. IRFL evaluates literal and figurative image recognition and retrieval, while AdMIRe evaluates image ranking for idiomatic and literal meanings \citep{yosef-etal-2023-irfl,pickard-etal-2025-semeval}. V-FLUTE frames figurative understanding as visual entailment \citep{saakyan-etal-2025-understanding}. More recent work also covers generated imagery: DIVA compares paired literal and idiomatic visualizations, and T2I-ReasonBench evaluates reasoning and image quality for prompts that include idioms \citep{he2026semiotic,sun-etal-2025-t2ireasonbench}. What remains less clear is whether an automatic score for generated idiom images aligns with human recovery of the intended meaning.

Human centered T2I studies further show that evaluation should reflect its intended use. CulturalFrames compares automatic metrics with human judgments of cultural alignment, while target user studies of accessible image generation emphasize the need for human assessment and oversight \citep{nayak-etal-2025-culturalframes,anschutz-etal-2024-images}. Building on this perspective, we evaluate a frozen \textbf{IRIS} implementation against two complementary English human targets: figurative-evidence ratings and image-only intended-meaning recovery.

\section{Problem Formulation and \textbf{IRIS}}
\label{sec:method}

\subsection{Evaluation Target}

\textbf{IRIS} evaluates whether a generated image supports the intended interpretation of an idiom. Let \(e\) denote an idiom expression, \(d_f\) its specified intended figurative meaning, \(d_l\) its specified literal interpretation, and \(I\) the generated image under evaluation. \textbf{IRIS} returns four diagnostic component readouts together with the primary derived score \Dfig{} and the optional secondary summary
\Siris{}:

\begin{equation}
\label{eq:target}
\mathrm{IRIS}(I,e,d_f,d_l)
=
\Bigl(
\underbrace{\Sfig,\Slit,\wice,\Daff}_{\mathrm{component\ readouts}};
\underbrace{\Dfig,\Siris}_{\mathrm{derived\ scores}}
\Bigr).
\end{equation}

\noindent \Sfig{}, \Slit{}, and \Daff{} are image-conditioned component readouts, whereas \wice{} is a text-only component readout determined by the idiom and its specified figurative meaning. Unlike these component readouts, \Dfig{} and \Siris{} are deterministic functions of the component readouts rather than direct evaluator outputs. \Dfig{} is the primary structured scalar derived from the component readouts when a single score is required, whereas \Siris{} is an optional secondary summary that additionally incorporates evaluative-polarity compatibility.

\textbf{IRIS} scores are interpreted with respect to explicitly defined human targets, consistent with measurement-theoretic views that score meaning depends on the target construct \citep{messick1995validity,jacobs2021measurement}. All reported scores lie in $[0,1]$ but depend on the evaluator, prompts, readout rules, and aggregation.

\subsection{Theory-Motivated Components}

\textbf{IRIS} is motivated by linguistic theories of idioms. \citet{nunberg1994idioms} describe figuration, decomposability, and affect as related properties of idiomatic meaning. These distinctions motivate separating figurative evidence from literal depiction, conditioning the contribution of literal evidence according to estimated decomposability, and retaining evaluative-polarity compatibility as a complementary diagnostic.

Idioms vary in how systematically constituent words map onto figurative meaning. Later psycholinguistic work treats this decomposability as graded rather than strictly categorical
\citep{gibbs1989analyzability,bulkes2017going}. Following these accounts, \textbf{IRIS} conditionally weights literal evidence according to estimated decomposability.

\begin{table}[t]
\centering
\small
\setlength{\tabcolsep}{3.5pt}
\renewcommand{\arraystretch}{1.12}

\begin{tabularx}{\columnwidth}{
@{}
>{\raggedright\arraybackslash}p{0.13\columnwidth}
>{\raggedright\arraybackslash}X
>{\raggedright\arraybackslash}p{0.28\columnwidth}
>{\centering\arraybackslash}p{0.20\columnwidth}
@{}
}
\toprule
\textbf{Comp.} &
\textbf{Target} &
\textbf{Frozen inputs} &
\textbf{Img. Used } \\
\midrule

$\Sfig$ &
Figurative evidence &
$I, d_f$ &
Yes \\

$\Slit$ &
Literal depiction &
$I, d_l$ &
Yes \\

$\wice$ &
Decomposability &
$e, d_f$ &
No \\

$\Daff$ &
Polarity compatibility &
\begin{tabular}[t]{@{}l@{}}
$e,d_f$: polarity\\
$I$: compatibility
\end{tabular} &
Mixed \\

\bottomrule
\end{tabularx}

\caption{IRIS component targets and frozen input interfaces. Full readout procedures are given in the supplementary material.}
\label{tab:iris-components}
\end{table}

The text-only decomposability score \(\wice(e,d_f)\in[0,1]\) operationalizes the notion of idiomatically combining expressions (ICEs) introduced by \citet{nunberg1994idioms}. It estimates how systematically an idiom's constituents map onto its specified figurative meaning. It averages two text-only judgments: distribution over constituent words and part-for-part mapping. Let
\(r_{\mathrm{dec}},r_{\mathrm{map}}\in[0,1]\) denote the corresponding normalized Yes probabilities obtained from the model's Yes/No next-token logits.

We define \(\wice(e,d_f)=\frac{r_{\mathrm{dec}}+r_{\mathrm{map}}}{2}\). A higher \wice{} indicates stronger evaluator support for a systematic constituent-to-meaning mapping. By construction, \wice{} is a text-only gate in \Dfig{}, not an image-level score.

Finally, \(\Daff(I,e,d_f)\in[0,1]\) is a mixed text--image readout of evaluative-polarity compatibility. Following the affective properties of idioms discussed by \citet{nunberg1994idioms}, the text-side stage first predicts the evaluative polarity (positive, negative, or neutral) associated with the specified idiom sense. The image-conditioned stage then evaluates whether the generated image expresses evaluative polarity compatible with that predicted polarity. This operationalization captures evaluative-polarity compatibility rather than the broader affective properties associated with idiomatic language.

\subsection{Derived Scores}
The primary structured scalar \Dfig{} combines figurative evidence with a literal contribution weighted by the text-side decomposability score:
\(\Dfig=\Sfig+\lambda\wice\Slit(1-\Sfig)\).

Here, \(\lambda\in[0,1]\) specifies the maximum literal contribution.
The literal contribution is \(\lambda\wice\Slit(1-\Sfig)\), so
\(\Dfig\in[\Sfig,1]\). The literal contribution is zero whenever
\(\lambda=0\), \(\wice=0\), \(\Slit=0\), or \(\Sfig=1\).
Consequently, \(\Dfig=\Sfig\) in these cases. Thus, literal depiction
can increase \Dfig{}, but never decrease it under the proposed
aggregation rule. This aggregation implements the theory-motivated
design of \textbf{IRIS} for integrating figurative and literal
evidence. The reported English studies did not support interpreting the
decomposability-gated literal contribution as a human recovery
mechanism (Supplementary Materials).

When an optional secondary summary is desired, evaluative-polarity compatibility further adjusts \(\Dfig\) as \(\Siris=\Dfig\bigl[(1-\mu)+\mu\Daff\bigr]\). Here, \(\mu\in[0,1]\) controls the contribution of evaluative-polarity compatibility. Since
\(\Daff\in[0,1]\), \(\Siris\in[\Dfig(1-\mu),\Dfig]\). We fix \(\lambda=.5\) and \(\mu=.3\) for the reported evaluation and examine alternative settings in post-hoc sensitivity analyses.

\textbf{IRIS} treats evaluative-polarity compatibility as a complementary diagnostic rather than a required component of the primary summary. \Siris{} remains an optional secondary summary because the current evidence does not support additional human-alignment gains beyond \Dfig{}.

\subsection{Framework and Frozen Instantiation}

\textbf{IRIS} is an evaluation framework rather than a specific evaluator: it defines the measurement constructs and deterministic aggregation, whereas the backbone, prompts, and readout procedures define a concrete implementation. All reported analyses use the fixed Qwen3.5-4B implementation described in Section~\ref{sec:freeze}. IRFL is used only for evaluator selection and freezing; independent human-alignment evidence comes from the two score-blind English studies described in the Evaluation Protocol.

\section{Evaluation Protocol}
\label{sec:protocol}

\subsection{Evaluation Resources and Frozen Snapshot}
\label{sec:data}
\textbf{MIRAGE} uses IdiomKB \citep{li2024idiomkb} only for idiom entries, each of which retains at least one source URL. We generated literal and figurative interpretations in English, Japanese, and Chinese, yielding six gloss fields per idiom.

\begin{table}[t]
\centering
\begin{tabular}{lrr}
\toprule
Language & Scored records & Represented idioms \\
\midrule
English  & 8,496 & 624 \\
Japanese & 3,162 & 267 \\
Chinese  & 3,583 & 300 \\
\midrule
Total    & 15,241 & -- \\
\bottomrule
\end{tabular}
\caption{Frozen multilingual automated-score snapshot used for the reported generator analyses. Counts refer to scored image outputs rather than requested generations or generation attempts.}
\label{tab:snapshot}
\end{table}

Images were produced with GPT Image 1 \citep{openai2025gptimage1}, FLUX.1-dev \citep{blackforestlabs2024flux1dev}, Gemini 2.5 Flash Image (``Nano Banana'')
\citep{google2025geminiimage}, PixArt-$\Sigma$ \citep{chen2024pixartsigma}, Qwen Image \citep{wu2025qwenimage}, and SDXL \citep{podell2023sdxl}. Each generator received either the idiom alone or the idiom together with its figurative meaning in the source language. Each scored record represents one generated image for one idiom under one prompting condition.

To assess multilingual semantic anchors, we audited 129 deduplicated Chinese and Japanese entries through independent native-speaker review, with adjudication when needed. The audit evaluates the retained figurative and literal interpretations rather than image recovery. Full procedures and results are reported in the supplementary material.

\subsection{Evaluator Selection and Fixed Instantiation}
\label{sec:freeze}

IRFL \citep{yosef-etal-2023-irfl} is used only for evaluator selection. A two-stage comparison selects Qwen3.5-4B, which is fixed for all subsequent \textbf{IRIS} scoring. The selected \Sfig{} and \Slit{} readouts use continuous two-stage question--criterion and long-checklist procedures, respectively. The complete evaluator comparison, selection statistics, prompts, and parsing procedures are reported in the supplementary material.

Before analyzing the MIRAGE human-validation outcomes, we
froze the evaluator backbone, prompts, parsing rules, \Sfig{}
and \Slit{} readouts, aggregation parameters
\(\lambda=.5\) and \(\mu=.3\), the designation of \Dfig{}
as the primary endpoint, validity and exclusion rules, and
the primary statistical tests. The freezing timeline and full
specification are documented in the supplementary material.

\subsection{English Human Evaluation}
Independent human-alignment evidence comes from two independently collected, score-blind English studies with complementary human targets.
\paragraph{Definition provided.}
The definition-provided study uses a random sample of 300 idiom--image pairs from 236 idioms, with three ratings per image. Annotators viewed each generated image together with its specified figurative meaning, but not the automatic scores. The primary human target is the mean 0--4 rating of figurative evidence rather than image-only meaning recovery. All 900 ratings are present. Ordinal Krippendorff's \(\alpha=.483\). Additional reliability analyses, including confidence intervals and leave-one-annotator-out analyses, are reported in the supplementary material.
Annotators also assigned each image a polarity label (positive, neutral, or negative). We evaluate \Daff{} only against majority-label evaluative-polarity compatibility. An image is considered compatible when its majority polarity matches the text-side polarity predicted by the frozen evaluator. Images with a two-to-one majority are retained, whereas the 18 images with three different labels are excluded.

\paragraph{Definition withheld.}
The human-definition-withheld study uses a random sample of 150 idiom--image pairs from 150 idioms, with four responses per image. Annotators viewed only the generated image and selected among the target figurative meaning, the idiom's literal meaning, two semantic distractors, and a ``none of the above'' option. They then reported confidence on a four-level scale ($1$: guessing; $4$: very confident). The primary human target is the mean signed confidence-weighted five-choice recovery score, assigning $+c/4$ to a correct response and $-c/4$ to an incorrect response, where $c\in\{1,2,3,4\}$. This protocol measures image-only intended-meaning recovery rather than free-form interpretation. Raw five-choice accuracy is retained as a secondary robustness endpoint. All 600 responses are present.

\subsection{Baselines and Statistical Analysis}
\label{sec:baselines}

We compare \Dfig{} with CLIPScore \citep{hessel-etal-2021-clipscore}, ImageReward \citep{xu2023imagereward}, TIFA \citep{hu2023tifa}, and two direct Qwen3.5-4B baselines. We also evaluate VQAScore with the official CLIP-FlanT5-XL (3B) and CLIP-FlanT5-XXL (11B) backbones \citep{lin2024vqascore}. For brevity, these variants are denoted VQAScore-XL and VQAScore-XXL throughout the remainder of the paper. The generic metrics receive the generated image together with the idiom and its specified figurative meaning and use the authors' released inference procedures without task-specific fine-tuning. The direct baselines replace the structured \textbf{IRIS} evaluation protocol with a single holistic prompt using either the idiom alone or the idiom together with its figurative meaning, followed by parser-based score normalization. They serve as holistic single-pass comparators rather than elicitation- or compute-matched ablations of \textbf{IRIS}.

Invalid outputs are not imputed. All paired comparisons use the pairwise common-valid subset of images available for both methods. Method-specific coverage is reported together with the corresponding results, and detailed invalid-output statistics are provided in the supplementary material.

For both English human studies, the estimand is image-level Kendall's $\tau_b$ association with the corresponding human target \citep{kendall1945ties}. Percentile 95\% confidence intervals are estimated using 10,000 idiom-cluster bootstrap replicates, retaining all images belonging to each sampled idiom. Paired score differences are recomputed on the same pairwise common-valid subset within every bootstrap replicate. Raw comparison $p$-values are obtained from paired randomization tests within idiom clusters and adjusted using the Holm procedure. \Dfig{} is the primary evaluation scalar for intended-meaning recovery comparisons.

\section{Human Alignment and Component Analysis}
\label{sec:results}

\subsection{Evidence for the Component Readouts}
\label{sec:external-grounding}

\textbf{IRIS} distinguishes external text-side alignment checks from evidence supporting the image-conditioned readouts. Table~\ref{tab:text-validation} summarizes the former, and Table~\ref{tab:image-validation} the latter.

\begin{table}[t]
\centering
\small
\setlength{\tabcolsep}{4pt}

\begin{tabularx}{\columnwidth}{
@{}
>{\raggedright\arraybackslash}p{0.27\columnwidth}
X
>{\raggedleft\arraybackslash}p{0.23\columnwidth}
@{}
}
\toprule
\textbf{Diagnostic} &
\textbf{Human target} &
\textbf{Evidence} \\
\midrule

\multicolumn{3}{@{}l}{\textit{Bulkes--Tanner human norms}
\citep{bulkes2017going}} \\

$\wice$
&
Decomposability
&
\makecell[r]{$\rho_s=.250$\\[-1pt]
{\small[.133,.361]}} \\

\addlinespace

\multicolumn{3}{@{}l}{\textit{SLIDE sentiment lexicon}
\citep{jochim-etal-2018-slide}} \\

Text polarity
&
Idiom polarity
&
\makecell[r]{$\kappa=.500$\\[-1pt]
{\small F1=.666}} \\

\bottomrule
\end{tabularx}

\caption{External alignment of the frozen text-side diagnostics. These analyses evaluate text-side constructs rather than image recovery.}

\label{tab:text-validation}

\end{table}

The text-only decomposability score \wice{} shows limited convergent alignment with the Bulkes--Tanner human norms on a 269-idiom overlap. The text-side polarity predictor is evaluated independently against the SLIDE idiom sentiment lexicon. These analyses evaluate frozen text-side constructs rather than image recovery.

\begin{table}[t]
\centering
\small
\setlength{\tabcolsep}{3pt}
\begin{tabularx}{\columnwidth}{
@{}
>{\raggedright\arraybackslash}p{0.27\columnwidth}
>{\raggedright\arraybackslash}p{0.44\columnwidth}
>{\raggedleft\arraybackslash}p{0.19\columnwidth}
@{}
}
\toprule
\textbf{Diagnostic} & \textbf{Human target} & \textbf{Evidence} \\
\midrule

\multicolumn{3}{@{}l}{\textit{IRFL selection set}} \\

$\Sfig$ &
Figurative judgment &
\makecell[r]{$\tau_b=.279$\\[-1pt]
{\small[.246,.312]}} \\

$\Slit$ &
Literal judgment &
\makecell[r]{$\tau_b=.380$\\[-1pt]
{\small[.351,.408]}} \\

\addlinespace

\multicolumn{3}{@{}l}{\textit{Score-blind \textbf{MIRAGE} studies}} \\

$\Dfig$ &
Figurative evidence &
\makecell[r]{$\tau_b=.493$\\[-1pt]
{\small[.434,.549]}} \\

$\Dfig$ (HDW) &
Meaning recovery &
\makecell[r]{$\tau_b=.351$\\[-1pt]
{\small[.247,.447]}} \\

$\Daff$ &
Polarity compatibility &
\makecell[l]{AUC$=.780$\\[-1pt]
{\small[.723,.833]}} \\
\bottomrule
\end{tabularx}

\caption{
Selection-set and independent English human-alignment evidence.
IRFL rows report the final evaluator-selection results rather
than independent validation. \textbf{MIRAGE} rows summarize
the two independent score-blind English studies. HDW denotes
the human-definition-withheld study, in which the figurative
definition was withheld only from human participants.
}

\label{tab:image-validation}

\end{table}

IRFL is used only to select and freeze the evaluator. Independent human alignment evidence then comes from two score-blind English studies on \textbf{MIRAGE}. The definition provided study evaluates agreement with human ratings of figurative evidence, whereas the definition withheld study evaluates image-only meaning recovery. We evaluate \Daff{} against human judgments of evaluative-polarity compatibility. 

\subsection{Human Alignment on Score-Blind English Samples}
\label{sec:system-comparison}

Table~\ref{tab:human-alignment} compares \Dfig{} with generic image-evaluation metrics and direct holistic Qwen judgments under two complementary English human targets. Each comparison uses the pairwise common-valid subset. 
\begin{table}[ht]
\centering
\small
\setlength{\tabcolsep}{2.8pt}
\renewcommand{\arraystretch}{1.08}

\begin{tabular*}{\columnwidth}
{@{\extracolsep{\fill}}lrrrr@{}}
\toprule
Comparator & $n$ & Baseline & \Dfig{} & $\Delta$ \\
\midrule

\multicolumn{5}{@{}l}{\textbf{Definition provided}} \\

CLIPScore
& 300 & .104 & .493 & $+.389^{\dagger}$ \\

ImageReward
& 300 & .216 & .493 & $+.277^{\dagger}$ \\

TIFA
& 263 & .122 & .490 & $+.368^{\dagger}$ \\

VQAScore-XL
& 300 & .176 & .493 & $+.317^{\dagger}$ \\

\textbf{VQAScore-XXL}
& 300 & \textbf{.383} & .493 & $+.110^{\dagger}$ \\

Qwen (idiom)
& 295 & .339 & .488 & $+.149^{\dagger}$ \\

Qwen (+ meaning)
& 300 & .369 & .493 & $+.124^{\dagger}$ \\

\midrule

\multicolumn{5}{@{}l}{\textbf{Definition withheld}} \\

CLIPScore
& 150 & .184 & .351 & $+.168^{\dagger}$ \\

ImageReward
& 150 & .237 & .351 & +.115 \\

TIFA
& 133 & .025 & .352 & $+.327^{\dagger}$ \\

VQAScore-XL
& 150 & .192 & .351 & $+.159^{\dagger}$ \\

VQAScore-XXL
& 150 & .230 & .351 & $+.122^{\dagger}$ \\

Qwen (idiom)
& 150 & .236 & .351 & +.115 \\

\textbf{Qwen (+ meaning)}
& 149 & \textbf{.262} & .358 & +.095 \\

\bottomrule
\end{tabular*}

\caption{
Human alignment measured by Kendall's $\tau_b$. Each comparison uses the pairwise common-valid subset.
$\Delta=\tau_b(\Dfig)-\tau_b(\mathrm{baseline})$. Qwen denotes direct holistic evaluation using either the idiom alone or the idiom together with its figurative meaning. $\dagger$ indicates that the paired 95\% idiom-cluster bootstrap confidence interval excludes zero. Detailed confidence intervals and Holm-adjusted paired randomization results are reported in the supplementary material. Sample sizes differ because each comparison uses its own pairwise common-valid subset.
}

\label{tab:human-alignment}
\end{table}

With the definition provided, \Dfig{} reaches Kendall's $\tau_b=.493$, higher than every tested comparator. The strongest generic metric is VQAScore-XXL ($.383$), and the paired improvement remains significant after Holm adjustment ($p=.0367$). The definition-withheld study evaluates image-only intended-meaning recovery. Here \Dfig{} reaches $\tau_b=.351$, with a numerically higher point estimate than every generic metric. Against the strongest direct holistic Qwen baseline, \Dfig{} also attains the higher point estimate on the common-valid subset ($.358$ versus $.262$). Statistical confirmation of this difference is left to future studies with larger samples.

The direct Qwen baselines share the same frozen Qwen3.5-4B backbone but replace the structured \textbf{IRIS} evaluation procedure with a single holistic prompt. The comparison contrasts the complete structured \textbf{IRIS} procedure with a single-pass holistic comparator under a shared evaluator backbone.

\subsection{Component Contributions}
\label{sec:ablation}

\begin{table}[t]
\centering
\small
\setlength{\tabcolsep}{4pt}
\renewcommand{\arraystretch}{1.08}

\begin{tabularx}{\columnwidth}{@{}lXrr@{}}
\toprule

\textbf{Score} &
\textbf{Added information} &
\textbf{$\tau_b$} &
\textbf{$\Delta$} \\
\midrule

$\Sfig$
&
Figurative evidence only
&
.486
&
-- \\

$\Dfig$
&
Gated literal evidence
&
.493
&
$+.007^{\dagger}$ \\

$\Siris$
&
Evaluative-polarity compatibility
&
.504
&
+.011 \\

\bottomrule
\end{tabularx}

\caption{
Sequential changes in human alignment on the definition-provided evaluation. $\Delta$ is computed relative to the preceding row. $\dagger$ indicates that the paired 95\% idiom-cluster bootstrap confidence interval excludes zero. Detailed confidence intervals are reported in the supplementary material.
}

\label{tab:component-contributions}
\end{table}
Starting from the figurative-evidence score, adding gated literal evidence yields a slightly higher alignment point estimate (.493 versus .486). Adding evaluative-polarity compatibility further increases the point estimate. Accordingly, \Dfig{} is used as the primary structured summary, whereas \Siris{} is retained as an optional secondary summary. Additional interaction analyses for the aggregation design are reported in the supplementary material.

\section{Multilingual Analysis of T2I Generators}
\label{sec:generators}

\begin{figure}[t]
\centering
\includegraphics[width=0.75\columnwidth]{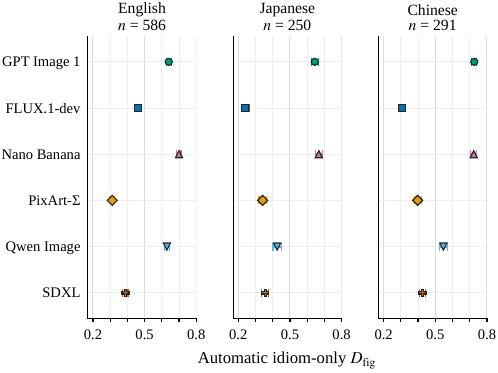}
\caption{
Idiom-only automatic \Dfig{} profiles for six T2I generators in English, Japanese, and Chinese. Points show mean \Dfig{} values for each generator, and bars show pointwise 95\% idiom-bootstrap confidence intervals.
}
\label{fig:generator-recovery}
\end{figure}

\begin{figure}[t]
\centering
\includegraphics[width=0.7\columnwidth]{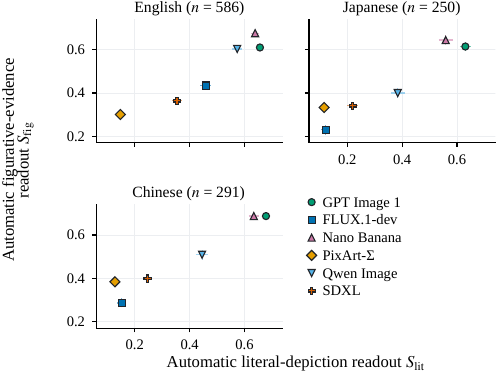}
\caption{
Automatic \Sfig{} and \Slit{} profiles on the same language-specific common-valid subsets as Figure~\ref{fig:generator-recovery}. Points show generator-specific idiom means; horizontal and vertical bars show pointwise 95\% idiom-bootstrap confidence intervals.
}
\label{fig:generator-components}
\end{figure}

\begin{figure}[t]
\centering
\includegraphics[width=0.7\columnwidth]{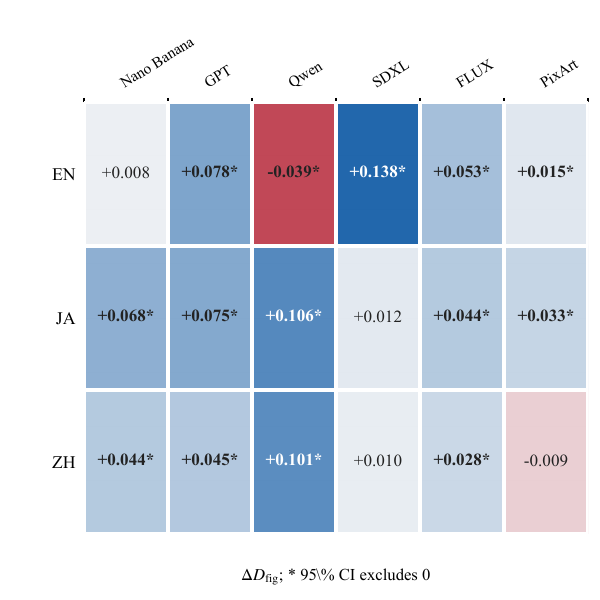}
\caption{
Paired changes in automatic \Dfig{} under definition conditioning. Each cell shows the \Dfig{} difference (definition-conditioned minus idiom-only) for one generator within one language (\(246 \leq n \leq 624\)). Multiple outputs are averaged within idiom and condition before pairing. Asterisks indicate descriptive pointwise 95\% confidence intervals excluding zero.
}
\label{fig:definition-effects}
\end{figure}

\noindent\textbf{Evaluation setting.}
We apply the fixed Qwen3.5-4B implementation of \textbf{IRIS} to outputs from six T2I generators within the English, Japanese, and Chinese inventories. The resulting automated diagnostic profiles are interpreted within each language inventory rather than as human-validated image recovery or measurements on a shared cross-language scale. Figures~\ref{fig:generator-recovery} and~\ref{fig:generator-components} use the idiom-only all-generator common-valid subset within each language (English: \(n=586\); Japanese: \(n=250\); Chinese: \(n=291\)). Point estimates are unweighted idiom means; pointwise percentile 95\% confidence intervals use 10,000 shared idiom-level bootstrap resamples. Figure~\ref{fig:definition-effects} instead uses all within-generator idiom pairs for which both prompting conditions are available. In two English definition-conditioned cells containing rerun outputs, scores are first averaged within idiom and condition, so each idiom contributes one paired difference.

\noindent\textbf{Within-inventory \Dfig{} profiles.}
Figure~\ref{fig:generator-recovery} describes automatic-score profiles within each inventory. In English, Nano Banana has the largest observed mean (.700), followed by GPT Image~1 (.640) and Qwen Image (.629). In Japanese, the two largest observed means are those of Nano Banana (.668) and GPT Image~1 (.644); in Chinese, they are those of GPT Image~1 (.726) and Nano Banana (.723). These summaries describe the observed automatic-score profiles within each language-specific idiom inventory, with confidence intervals summarizing uncertainty around the reported generator means.

\noindent\textbf{Component-level automatic profiles.}
Figure~\ref{fig:generator-components} retains the separate \Sfig{} and \Slit{} readouts to describe component-level automatic profiles. For example, within the Japanese inventory, Nano Banana and GPT Image~1 have observed \Dfig{} means of .668 and .644, while their \((\Sfig,\Slit)\) means are \((.644, .559)\) and \((.614, .630)\), respectively. The corresponding point-estimate differences are \(+.030\) on \Sfig{} and $-.072$ on \Slit{}. These component-level differences show that similar overall \Dfig{} scores can arise from different combinations of figurative evidence and literal depiction.

\noindent\textbf{Definition-conditioning comparisons.}
Figure~\ref{fig:definition-effects} summarizes the change in automatic \Dfig{} under definition conditioning across the 18 language--generator cells. Mean differences are positive in 16 cells and negative in two. Pointwise 95\% confidence intervals exclude zero in 14 cells (13 positive and one negative). These pointwise intervals are reported descriptively. The largest positive differences are observed for SDXL in English (\(+.138\)) and Qwen Image in Japanese (\(+.106\)) and Chinese (\(+.101\)). Negative differences are observed for Qwen Image in English (\(-.039\)) and PixArt-$\Sigma$ in Chinese (\(-.009\)).
\begin{figure}[t]
\centering
\includegraphics[width=0.75\columnwidth]{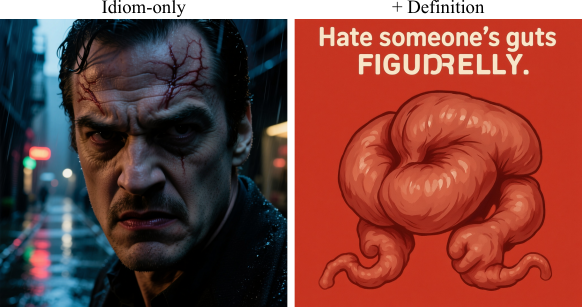}
\caption{
Retained English Qwen Image pair for ``hate someone's guts.'' The left image is idiom-only and the right image is definition-conditioned. The corresponding automatic readouts change from \(\Dfig=.804\) and \(\Slit=.114\) to \(\Dfig=.407\) and \(\Slit=.659\), illustrating how automatic component profiles can differ between the two prompting conditions.
}
\label{fig:definition-reversal-case}
\end{figure}
Figure~\ref{fig:definition-reversal-case} shows one retained generator--idiom pair from the evaluation. For this pair, definition conditioning is associated with lower \Dfig{} and higher \Slit{}. Taken together, these analyses show how the fixed \textbf{IRIS} protocol characterizes generator behavior at the inventory, component, condition, and item levels.

\noindent\textbf{Implications.} These analyses illustrate how \textbf{IRIS} can support generator analysis under a fixed evaluation protocol. Specifically, they enable comparisons of generator behavior within the same language-specific evaluation setting, reveal complementary patterns across figurative evidence, literal depiction, and definition conditioning, and highlight representative cases for qualitative inspection.

\section{Limitations and Conclusion}
\label{sec:conclusion}

\paragraph{Limitations}

\textbf{IRIS} is intended as a framework rather than a single evaluator. Although the reported implementation was selected through systematic evaluator comparison, the present validation concerns one frozen implementation, and future work will examine whether the same measurement properties hold across additional implementations. The current diagnostic profile covers image-conditioned figurative evidence, literal depiction, text-only decomposability, and evaluative-polarity compatibility, with the latter representing one aspect of idiomatic affect rather than the full affective construct. Independent human-alignment evidence is provided by two complementary score-blind English studies, while native-speaker audits provide bounded support for the multilingual semantic anchors. Extending the same human-alignment protocol to additional languages would further strengthen the evidence for multilingual use.

\paragraph{Conclusion}

\textbf{IRIS} reframes idiom-image evaluation around intended-meaning recovery rather than surface correspondence. Instead of relying on a single holistic score, it combines complementary diagnostic evidence with a structured summary evaluated against explicit human targets. Across two complementary score-blind English studies, the fixed \textbf{IRIS} implementation shows higher human-alignment estimates than the tested generic metrics, with the clearest evidence obtained for definition-provided figurative judgments. Its application within the English, Japanese, and Chinese inventories further illustrates how a shared diagnostic framework can support language-specific automatic generator analysis.

More broadly, \textbf{IRIS} illustrates a human centered approach to evaluating figurative image generation. Automatic scores are used to support transparent research comparison, prompt analysis, and human review under a fixed measurement protocol, rather than to replace human judgment. This measurement framework provides a basis for future multilingual validation and for transparent evaluation in applications including language learning and cross cultural communication.

\bibliography{aaai2027}



\end{document}